\documentclass[letterpaper]{article} 
\usepackage{aaai2027}  
\usepackage[hyphens]{url}  
\usepackage{graphicx} 
\usepackage{natbib}  
\usepackage{caption} 
\usepackage{algorithm}

\usepackage{amsmath} 
\usepackage{multirow}
\usepackage{algpseudocode}
\usepackage{xcolor}
\usepackage{booktabs}
\usepackage{tabularx}
\usepackage{amsmath}
\usepackage{booktabs}
\usepackage{tabularx}
\usepackage{array}
\usepackage{makecell}
\usepackage{amssymb}
\usepackage{newfloat}
\usepackage{listings}
\DeclareCaptionStyle{ruled}{labelfont=normalfont,labelsep=colon,strut=off} 
\floatstyle{ruled}
\newfloat{listing}{tb}{lst}{}
\floatname{listing}{Listing}

\usepackage{booktabs}

\title{Fast4DGS: Optimizing 4D Gaussian Splatting in Minutes}
\author{
    Yunqi Gao\textsuperscript{\rm 1},
    Zhanfeng Liao\textsuperscript{\rm 2},
    Jiajun Zhang\textsuperscript{\rm 2},
    Guoqing Zheng\textsuperscript{\rm 3},\\
    Wei Min\textsuperscript{\rm 4},
    Leyuan Liu\textsuperscript{\rm 1}\corresponding,
    Yebin Liu\textsuperscript{\rm 2}\corresponding
}
\affiliations{
     \textsuperscript{\rm 1}National Engineering Research Center for Educational Big Data, Central China Normal University\\
    \textsuperscript{\rm 2}Department of Automation, Tsinghua University\\
    \textsuperscript{\rm 3}Changchun Institute of Optics, Fine Mechanics and Physics, Chinese Academy of Sciences\\
    \textsuperscript{\rm 4}Shadow AI\\
    gaoyunqi@mails.ccnu.edu.cn
    }

\begin{document}

\maketitle

\begin{abstract}
4D Gaussian Splatting (4DGS) enables high-quality dynamic novel-view synthesis with real-time rendering, yet reconstruction remains slow due to large-scale spatiotemporal optimization. Existing 4DGS methods largely rely on iteration-intensive first-order optimizers such as Adam. Although recent work has explored second-order optimization to accelerate static 3DGS, extending them to 4DGS is non-trivial: global solvers are prohibitively expensive, whereas attribute-wise local solvers ignore structured couplings induced by motion and temporal visibility. To this end, we present Fast4DGS, a structure-aware second-order optimization framework for efficient 4DGS reconstruction. Our observation is that the local Hessian of each dynamic Gaussian exhibits a clear block structure, with dominant second-order interactions concentrated within a few parameter groups and weaker interactions across groups. We therefore partition each Gaussian’s parameters into compact blocks and solve the resulting local Newton systems in parallel across Gaussians, preserving dominant couplings without forming the global Hessian. To stabilize stochastic local updates across views and time, we introduce spatiotemporal selected-tile supervision, which traces the Gaussians contributing to high-error tiles and leverages their projections in neighboring observations to provide complementary constraints. Finally, we reuse these error-weighted contribution statistics for contribution-aware density control, focusing densification on persistently under-reconstructed regions and pruning ineffective Gaussians. Experiments on multiple benchmarks demonstrate that Fast4DGS achieves a 5x optimization speedup over prior arts while maintaining competitive rendering quality.
\end{abstract}


\section{Introduction}
\begin{figure}
    \centering
    \includegraphics[width=0.98\linewidth]{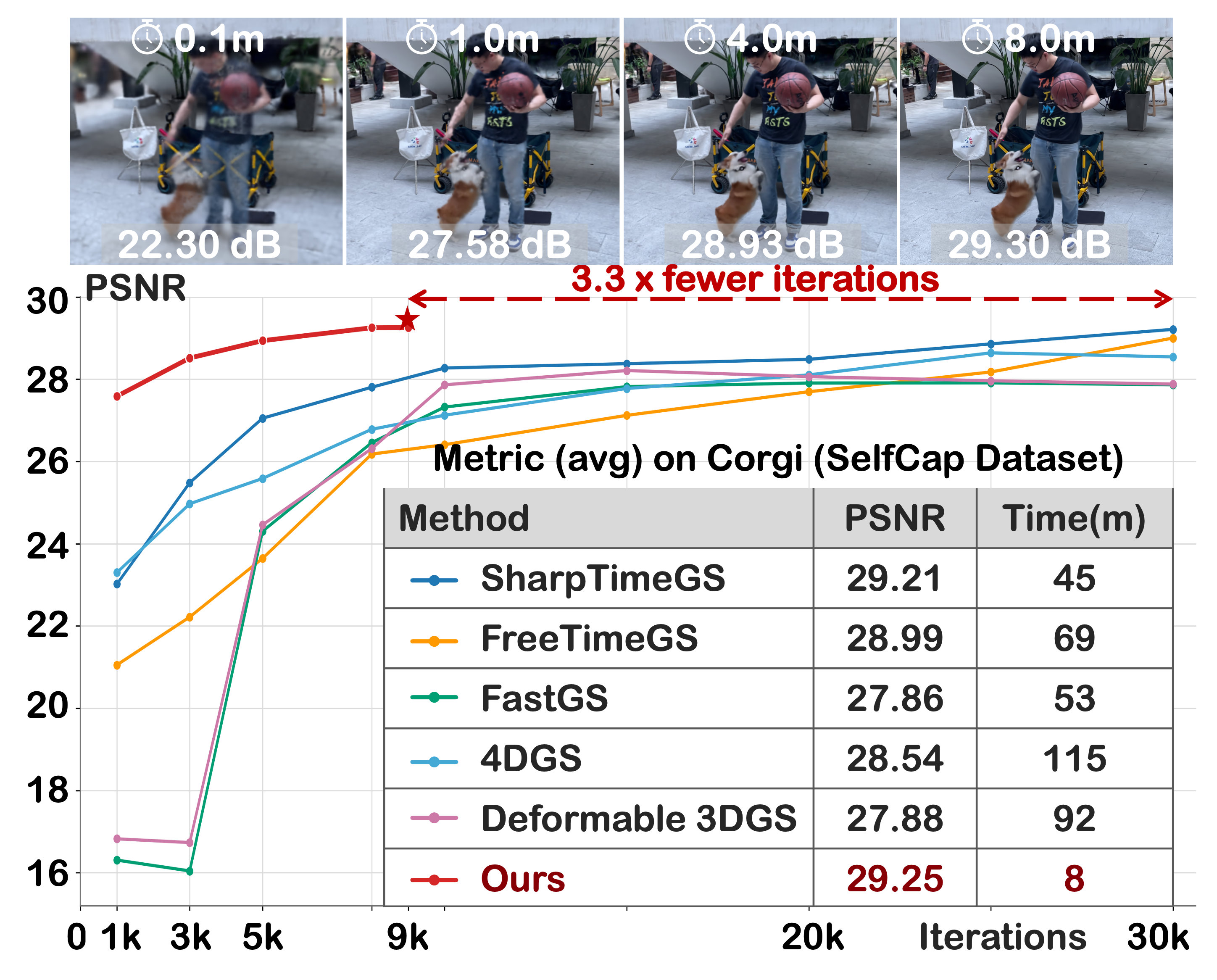}
    \caption{
    Optimization efficiency on the Corgi scene from SelfCap. Fast4DGS reaches competitive rendering quality in only 8 minutes, using 3.3× fewer iterations and outperforming the fastest prior method by over 5× in optimization speed.
    }
    \label{fig:teaser}
\end{figure}

Dynamic novel-view synthesis aims to generate photorealistic free-viewpoint videos of time-varying scenes, supporting immersive applications such as VR/AR and telepresence.
4D Gaussian Splatting (4DGS) has emerged as an efficient representation for this task, combining explicit Gaussian primitives with temporal modeling to enable high-quality rendering at real-time rates.
Despite this rendering efficiency, constructing a scene-specific 4DGS representation remains time-consuming, as a large-scale, high-dimensional model must be fitted to observations across views and time. Thus, 4DGS has substantially alleviated the rendering bottleneck, yet the optimization bottleneck remains.

Recent efforts to accelerate static 3DGS offer a natural starting point. Beyond faster rasterization and density control~\cite{ren2026fastgs,mallick2024taming,chen2025dashgaussian}, 
several methods employ Hessian-based second-order solvers to reduce the number of optimization iterations.
Some preserve broad parameter interactions by solving large scene-level LM/Gauss–Newton systems \cite{3dgslm}, but require costly iterative linear solves; others avoid the global Hessian through small attribute-wise Newton systems under an approximate separability assumption \cite{lan20253dgs2, 3dgs2TR}.
Neither strategy transfers directly to 4DGS, because the additional motion and temporal parameters are intrinsically coupled. For example, a Gaussian’s position, velocity, temporal center, lifespan, and opacity jointly determine where and when it contributes to the rendered sequence, producing non-negligible second-order coupling among these attributes.
These observations reveal a fundamental trade-off: globally preserving these interactions is prohibitively expensive, while independent attribute updates discard the couplings needed for coordinated dynamics.
The key question is therefore: what is the appropriate unit of second-order optimization for 4DGS?

To answer this question, we analyze the per-Gaussian Hessian of motion-based 4DGS. As shown in Fig.~\ref{fig:block_hessian}, dynamic Gaussian parameters are neither fully separable nor densely coupled. Instead, dominant second-order interactions concentrate within a few compact parameter groups, while interactions across groups are substantially weaker. In particular, motion and temporal-visibility parameters are strongly coupled, scale and rotation jointly determine Gaussian shape, whereas color is comparatively decoupled. This suggests that the appropriate unit of second-order optimization is neither the entire scene nor an individual attribute, but a compact parameter block within each dynamic Gaussian.

Based on this observation, we introduce Fast4DGS, a structure-aware second-order optimization framework for 4DGS reconstruction. 
Specifically, we treat each dynamic Gaussian as a local optimization unit and partition its parameters into motion, shape, and color blocks according to the observed coupling structure. For each block, we jointly compute the second-order optimal update for its coupled parameters, while omitting the comparatively weak interactions across blocks. 
This preserves dominant intra-block interactions while avoiding both the global Hessian and costly scene-level iterative solves.
To stabilize stochastic local updates across views and time, we introduce spatiotemporal selected-tile supervision, which identifies the Gaussians contributing to high-error tiles and projects them into neighboring observations to obtain complementary constraints.
This mitigates the spatial and temporal overshoot caused by single-observation local updates at low computational cost.
Finally, we reuse the error-weighted alpha-compositing contributions accumulated across observations to guide density control. Gaussians that consistently contribute to high-error regions are densified, whereas mature Gaussians with persistently low contributions are pruned.
We evaluate our method on multiple dynamic-scene datasets. Compared with the Adam-based motion-based 4DGS baseline, our method consistently achieves over \textbf{$5\times$} training acceleration while maintaining rendering quality, as shown in Fig.~\ref{fig:teaser}. In sum, we present the following main contributions:
\begin{itemize}
\item We propose a block-structured second-order optimizer for 4DGS that enables faster and more stable convergence.
\item We propose a spatio-temporal high-error tile sampling strategy to mitigate the overshoot of local Newton updates at low computational cost.
\item We propose a contribution-aware density control strategy that uses error-weighted per-Gaussian statistics to guide adaptive densification and pruning.
\end{itemize}

\section{Related Work}
\subsection{Dynamic Gaussian-Based Methods}
3D Gaussian Splatting (3DGS)~\cite{3DGS} enables high-quality real-time novel-view synthesis for static scenes. Its dynamic extensions can be broadly categorized into deformation-based and motion-based methods.
Deformation-based methods~\cite{yang2024deformable,bae2024per,qingming2025modgs,guo2024motion,lu20243d,shaw2024swings,zhu2024motiongs,liang2025gaufre,xu2024grid4d,kim20244d,4k4d} typically rely on implicit structures such as multi-layer perceptrons (MLPs) or low-rank K-Plane representations to continuously predict and adjust Gaussian parameters over time, thereby modeling the dynamic evolution of scenes.
Motion-based representation methods~\cite{yang2024real,lee2024fully,luiten2024dynamic,xu2024representing,wang2025freetimegs,liao2026sharptimegs} explicitly introduce the temporal dimension into the original Gaussian Splatting framework, extending the Gaussian representation to include 4D position and 4D covariance matrix for direct spatiotemporal modeling.
For example, 
SharpTimeGS~\cite{liao2026sharptimegs} introduces learnable Gaussian lifespans to regulate temporal activation and motion and guide densification, enabling unified modeling of static and dynamic regions.
Despite their efficient rendering, these dynamic Gaussian Splatting methods still require time-consuming optimization.

\subsection{Accelerating Gaussian Splatting}
Static Gaussian Splatting achieves high-quality real-time rendering with explicit Gaussian primitives, yet its training and rendering efficiency can still be limited by the rapid growth of Gaussian primitives and the redundant or imbalanced computation in the rasterization pipeline. 
To control primitive growth, several methods~\cite{ren2026fastgs,mallick2024taming,chen2025dashgaussian,mcmc,hanson2025speedy,MobileGS,feng2025flashgs,fang2024mini,fasterGS,xu2026pushing} reduce computational overhead through improved densification and pruning strategies. FastGS~\cite{ren2026fastgs} guides densification and pruning with multi-view reconstruction consistency. 
These strategies have also been extended to dynamic Gaussian representations~\cite{ren2026fastgs}.
In dynamic scenes~\cite{yuan20261000+,luo2026instant4d,dass,ren2026fastgs}, efficiency gains often come from simplifying representations or filtering spatiotemporal redundancy. 
Instant4D~\cite{luo2026instant4d} simplifies shape optimization by fixing rotations and using a single spatial scale per Gaussian.
FastGS-D3DGS~\cite{ren2026fastgs} accelerates Deformable-3DGS training through multi-view consistent densification and pruning.
4DGS-1K~\cite{yuan20261000+} improves rendering efficiency through spatiotemporal pruning and temporal filtering.
Alongside these representation and sampling advances, other works~\cite{3dgslm,3dgs2TR,dong2026turbogs,lan20253dgs2} also improve training efficiency through advanced optimizers and more efficient rasterization. 
3DGS-LM~\cite{3dgslm} accelerates convergence by replacing first-order optimizers such as Adam~\cite{kingma2014adam} with a Levenberg--Marquardt optimizer. 
3DGS$^2$~\cite{lan20253dgs2} exploits Gaussian parameters to perform parallel local Newton updates, achieving substantially faster convergence. 
Dynamic Gaussian attributes exhibit non-negligible coupling.
We therefore develop a block-wise Newton optimizer that jointly updates coupled parameters within each block while neglecting weaker cross-block interactions.
\section{Background}
\subsection{Review of Motion-Based 4D Gaussian Splatting}
\label{sec:review_4dgs}

To model time-varying geometry and appearance in dynamic 3D scenes, we employ a simplified explicit motion-based 4D Gaussian representation~\cite{wang2025freetimegs,liao2026sharptimegs}.
This representation augments each
spatial Gaussian primitive with temporal attributes, enabling its
position and appearance to be continuously evaluated at arbitrary
timestamps.
Specifically, each Gaussian primitive is parameterized by eight groups
of attributes. Its spatial and appearance attributes comprise
position $\mathbf{X}$, scale $\mathbf{S}$, rotation
$\mathbf{R}$, base opacity $O$, and spherical harmonic coefficients
$\mathbf{C}$. Its temporal attributes comprise time anchor $T$,
velocity $\mathbf{v}$, and temporal scale $\sigma_t$.

At timestamp $t$, the primitive is propagated to its time-dependent
position and effective opacity according to:
\begin{equation}
\begin{aligned}
    \mathbf{X}_t
    &= 
    \mathbf{X}
    +
    \mathbf{v}
    \frac{2(t-T)}
    {1+\sigma_t^2},\\
    \widetilde{O}_{t}
    &= 
    O\exp\left(
        -\frac{(t-T)^{2}}{2\sigma_t^{2}}
    \right),
\label{eq:temporal_motion}
\end{aligned}
\end{equation}
where the factor $2/(1+\sigma_t^2)$ modulates the effective
displacement according to the temporal extent of the primitive.

At each timestamp, the resulting time-conditioned Gaussians are projected into screen space and alpha-composited using the differentiable rasterization
procedure of 3DGS~\cite{3DGS}:
\begin{equation}
    \mathbf{c}
    =
    \sum_{i=1}^{n}
    \mathbf{c}_{i}\alpha_{i}
    \prod_{j=1}^{i-1}
    \left(
        1-\alpha_{j}
    \right),
    \label{eq:rasterized_color}
\end{equation}
where $\mathbf{c}\in\mathbb{R}^{3}$ denotes the rasterized pixel
color, $\mathbf{c}_{i}\in\mathbb{R}^{3}$ denotes the
view-dependent color of the $i$-th Gaussian, and $\alpha_i$ is its
effective alpha value at the current pixel. 

\subsection{Optimization Preliminaries}
\label{sec:optimization_preliminaries}

Existing 4DGS methods~\cite{yang2024real,liao2026sharptimegs}
typically rely on stochastic first-order optimizers such as
Adam~\cite{kingma2014adam}, and often require tens of thousands of
iterations to sufficiently reduce the reconstruction loss. To improve optimization efficiency, we incorporate second-order information of the objective.  Given the current parameters
$\mathbf{x}$ and an increment $\Delta\mathbf{x}$, the objective is
locally approximated as
\begin{equation}
\begin{aligned}
    L(\mathbf{x}+\Delta\mathbf{x})
    \approx{}&
    L(\mathbf{x})
    +
    \mathbf{g}^{\top}\Delta\mathbf{x}
    +
    \frac{1}{2}
    \Delta\mathbf{x}^{\top}
    \mathbf{H}
    \Delta\mathbf{x},
\end{aligned}
\label{eq:second_order_taylor}
\end{equation}
where
$\mathbf{g}=\nabla_{\mathbf{x}}L(\mathbf{x})$
and
$\mathbf{H}=\nabla_{\mathbf{x}}^{2}L(\mathbf{x})$
denote the gradient and Hessian, respectively. 
The gradient provides first-order information about the local descent
direction, whereas the Hessian characterizes the local curvature of the loss function and the second-order coupling among different parameters.

However, assembling and solving this system over all Gaussian
parameters incurs prohibitive computational and memory costs.
For static scenes, 3DGS$^{2}$~\cite{lan20253dgs2} addresses this issue
through attribute-wise local Newton updates. Directly extending such
an attribute-wise decomposition to motion-based 4DGS is non-trivial,
because the additional temporal attributes introduce structured
intra-Gaussian couplings. This motivates the block-structured local
second-order formulation presented next.

\section{Method}
\begin{figure}
    \centering
    \includegraphics[width=1\linewidth]{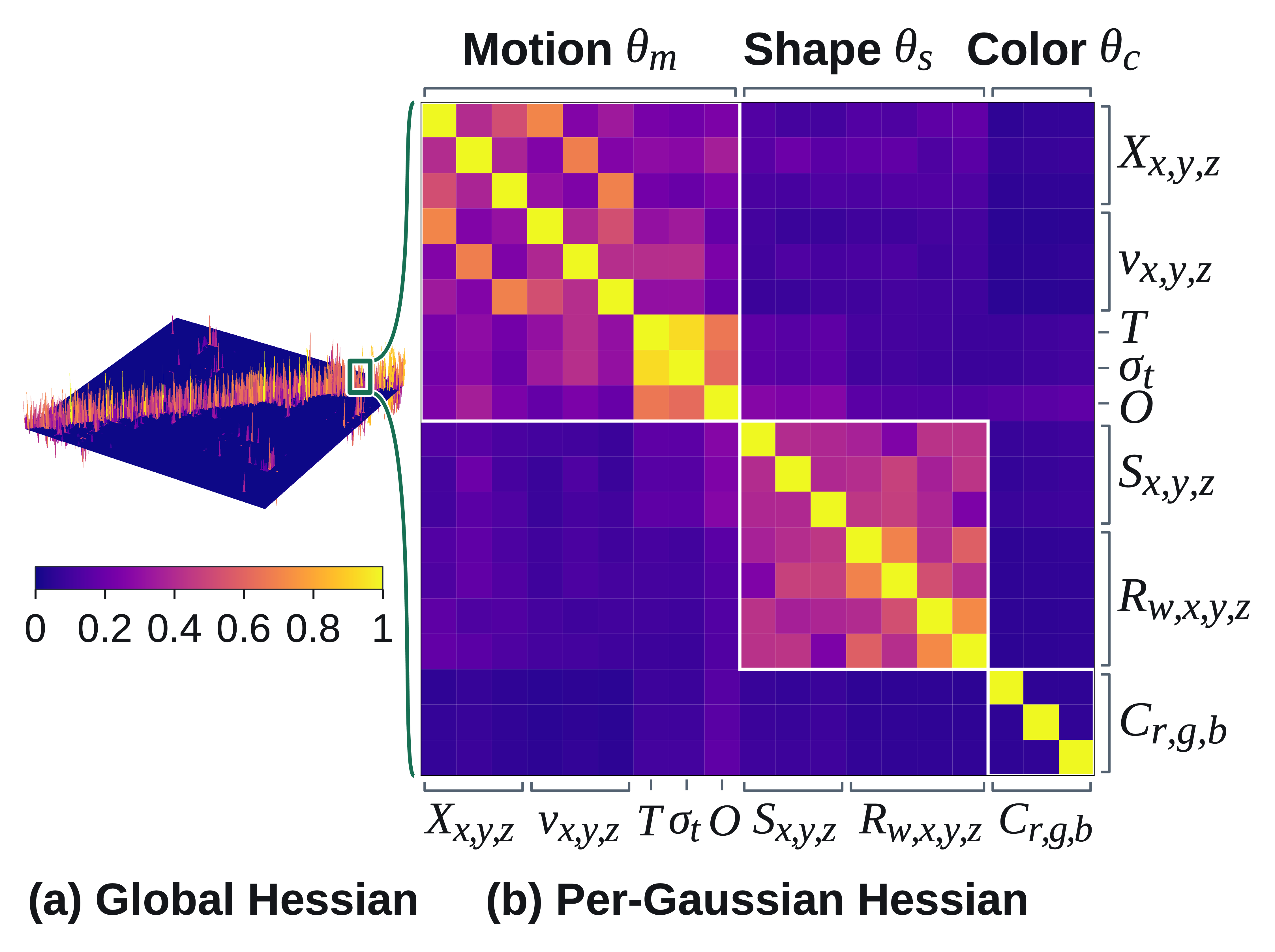}
\caption{\textbf{Hessian visualization of 4DGS.} We visualize the normalized Hessian magnitudes computed from one training image. (a) The global Hessian exhibits sparse cross-Gaussian couplings. (b) Zooming in on a per-Gaussian Hessian block reveals a clear block-dominant structure, with second-order couplings primarily
concentrated within parameter blocks and comparatively weaker couplings across blocks.
}
    \label{fig:block_hessian}
\end{figure}
\subsection{Overview}
By analyzing the empirical per-Gaussian Hessians of motion-based 4DGS, we observe a clear block-dominant structure, as shown in Fig.~\ref{fig:block_hessian}. Specifically, second-order couplings are primarily concentrated within the motion, shape, and color blocks, while cross-block couplings are comparatively weaker. Based on this observation, we propose \textit{Stochastic Block Newton}, which approximates the local Newton system with three compact block-wise subsystems.  
To mitigate overshoot in stochastic second-order updates from a single view and timestamp, we introduce \textit{Spatio-Temporal Selected-Tile Supervision}, which efficiently incorporates complementary constraints from neighboring views and times. Finally, \textit{Contribution-Aware Density Control} reuses Gaussian contribution statistics from high-error regions to guide densification in under-reconstructed areas and remove redundant Gaussians with persistently low contributions.
\subsection{Stochastic Block Newton}
Based on the observed Hessian structure, we partition the parameters
of each Gaussian into three compact blocks and optimize them in
separate Newton sub-steps. The motion block jointly optimizes position
$\mathbf{X}$, velocity $\mathbf{v}$, time anchor $T$, temporal scale
$\sigma_t$, and opacity $O$. The shape
block jointly optimizes scale $\mathbf{S}$ and rotation $\mathbf{R}$,
while the color block optimizes the spherical-harmonic coefficients
$\mathbf{C}$.

For each parameter block $b$, the local Newton update is:
\begin{equation}
    \Delta \boldsymbol{\theta}_{b}
    =
    -
    \left(
        \frac{\partial^{2}L}
        {\partial \boldsymbol{\theta}_{b}^{2}}
    \right)^{-1}
    \left(
        \frac{\partial L}
        {\partial \boldsymbol{\theta}_{b}}
    \right)^{\top},
    b\in\{\mathrm{m},\mathrm{s},\mathrm{c}\},
\end{equation}
where:
$\boldsymbol{\theta}_{b}
\in
\{
\boldsymbol{\theta}_{\mathrm{m}},
\boldsymbol{\theta}_{\mathrm{s}},
\boldsymbol{\theta}_{\mathrm{c}}
\}$
denotes one of the motion, shape, and color optimization blocks. Using the chain rule, the gradient and Hessian of the loss with
respect to each parameter block are computed as:
{\small
\begin{equation}
    \frac{\partial L}
    {\partial \boldsymbol{\theta}_{b}}
    =
    \frac{\partial L}
    {\partial \mathbf{c}}
    \frac{\partial \mathbf{c}}
    {\partial \boldsymbol{\theta}_{b}},
    \\
    \frac{\partial^{2}L}
    {\partial \boldsymbol{\theta}_{b}^{2}}
=
    \left(
        \frac{\partial \mathbf{c}}
        {\partial \boldsymbol{\theta}_{b}}
    \right)^{\top}
    \frac{\partial^{2}L}
    {\partial \mathbf{c}^{2}}
    \frac{\partial \mathbf{c}}
    {\partial \boldsymbol{\theta}_{b}}
    +
    \frac{\partial L}
    {\partial \mathbf{c}}
    \frac{\partial^{2}\mathbf{c}}
    {\partial \boldsymbol{\theta}_{b}^{2}}.
\label{eq:chain_rule_hessian}
\end{equation}
}

In our implementation, the loss function is defined as a weighted
combination of the $L_2$ reconstruction loss and the SSIM loss:
\begin{equation}
    {L}
    =
    \lambda_{2}{L}_{2}
    +
    \lambda_{\mathrm{S}}{L}_{\mathrm{S}},
    \label{eq:image_loss}
\end{equation}
where $L_{2}$ is the mean squared reconstruction loss and
${L}_{\mathrm{S}}$ is the SSIM loss. The analytic expressions for
$\partial L/\partial\mathbf{c}$ and
$\partial^{2}L/\partial\mathbf{c}^{2}$
are provided in the Supp.

\paragraph{Motion block solve.}
For readability, we omit the Gaussian index in this paragraph. The
motion block is defined as
\begin{equation}
    \boldsymbol{\theta}_{m}
    =
    [\mathbf{X}^{\top},\mathbf{v}^{\top},T,s_t,o]^{\top}
    \in\mathbb{R}^{9},
\end{equation}
where $\mathbf{X}$ and $\mathbf{v}$ denote the canonical position and
velocity, respectively, $T$ denotes the time anchor, and $s_t$ and
$o$ denote the raw temporal scale and raw opacity.  The corresponding
physical temporal scale and base opacity are parameterized as
$\sigma_t=\exp(s_t)$ and $O=\operatorname{sigmoid}(o)$, respectively.

At rendering time $t$, the motion block jointly determines the
time-dependent position and effective opacity. 
The time-dependent position $\mathbf{X}_t$ and effective opacity follow Eq.~\eqref{eq:temporal_motion}. 
The remaining Gaussian attributes are held fixed during the motion
solve. We collect the time-dependent quantities into the effective
rendering state
\begin{equation}
    \mathbf{z}_{m}
    =
    \left[
        \mathbf{X}_{t}^{\top},
        \widetilde{O}_{t}
    \right]^{\top}
    \in\mathbb{R}^{4}.
\label{eq:motion_effective_state}
\end{equation}
The Jacobian of the rasterized color with respect to the motion block is:
\begin{equation}
\begin{aligned}
    \frac{\partial\mathbf{c}}
    {\partial\boldsymbol{\theta}_{m}}
    =
    \frac{\partial\mathbf{c}}
    {\partial\mathbf{z}_{m}}
    \frac{\partial\mathbf{z}_{m}}
    {\partial\boldsymbol{\theta}_{m}}
    \in\mathbb{R}^{3\times9}.
\end{aligned}
\label{eq:motion_attribute_jacobian}
\end{equation}

Since $\mathbf{c}\in\mathbb{R}^{3}$ is vector-valued, the following second-order chain rule is interpreted channel-wise:
{\small
\begin{equation}
\begin{aligned}
    \frac{\partial^{2}\mathbf{c}}
    {\partial\boldsymbol{\theta}_{m}^{2}}
    ={}&
    \left(
        \frac{\partial\mathbf{z}_{m}}
        {\partial\boldsymbol{\theta}_{m}}
    \right)^{\top}
    \frac{\partial^{2}\mathbf{c}}
    {\partial\mathbf{z}_{m}^{2}}
    \frac{\partial\mathbf{z}_{m}}
    {\partial\boldsymbol{\theta}_{m}}
    \\
    &+
    \sum_{q\in\{x,y,z\}}
    \frac{\partial\mathbf{c}}
    {\partial X_{t,q}}
    \frac{\partial^{2}X_{t,q}}
    {\partial\boldsymbol{\theta}_{m}^{2}}
    +
    \frac{\partial\mathbf{c}}
    {\partial\widetilde{O}_{t}}
    \frac{\partial^{2}\widetilde{O}_{t}}
    {\partial\boldsymbol{\theta}_{m}^{2}},
\end{aligned}
\label{eq:motion_color_hessian}
\end{equation}
}
where $X_{t,q}$ denotes the $q$-th Cartesian component of
$\mathbf{X}_{t}$. The first term propagates the renderer-side
derivatives through the effective state, whereas the remaining terms
capture the nonlinear effects induced by the temporal position and
activation mappings.

\paragraph{Shape block solve.}
Unlike separate scaling and rotation updates, we jointly optimize them as a shape block:
\begin{equation}
    \boldsymbol{\theta}_{s}
    =
    \left[
        \boldsymbol{\ell}^{\top},
        \mathbf{q}^{\top}
    \right]^{\top}
    \in\mathbb{R}^{7},
\end{equation}
where
$\boldsymbol{\ell}=\log(\mathbf{S})$ is the unconstrained log-scale
corresponding to the physical Gaussian scale
$\mathbf{S}=\exp(\boldsymbol{\ell})$, and $\mathbf{q}$ is the raw
quaternion whose normalized form defines the rotation
$\mathbf{R}=\operatorname{Rot}(\mathbf{q}/\|\mathbf{q}\|_2)$.
The scale and rotation determine the 3D covariance and its
projected image-space covariance:
\begin{equation}
    \mathbf{A}
    =
    \mathbf{R}
    \operatorname{diag}
    \left(
        e^{2\boldsymbol{\ell}}
    \right)
    \mathbf{R}^{\top},
    \boldsymbol{\Sigma}
    =
    \mathbf{J}_{\pi}
    \mathbf{R}_{c}
    \mathbf{A}
    \mathbf{R}_{c}^{\top}
    \mathbf{J}_{\pi}^{\top},
\label{eq:shape_covariance}
\end{equation}
where
$\mathbf{R}_{c}$ is the rotational component of the world-to-camera
transformation, and $\mathbf{J}_{\pi}$ is the Jacobian of perspective
projection evaluated at the Gaussian center in camera space.
The shape-block Jacobian is:
\begin{equation}
\begin{aligned}
    \frac{\partial\mathbf{c}}
    {\partial\boldsymbol{\theta}_{s}}
    &=
    \frac{\partial\mathbf{c}}
    {\partial G}\left(
    \frac{\partial G}
    {\partial\boldsymbol{\Sigma}}
    :
    \frac{\partial\boldsymbol{\Sigma}}
    {\partial\boldsymbol{\theta}_{s}}\right)
    \\
    &=
    \left[
        \frac{\partial\mathbf{c}}{\partial G}
        \left(
            \frac{\partial G}{\partial\boldsymbol{\Sigma}}
            :
            \frac{\partial\boldsymbol{\Sigma}}
            {\partial\boldsymbol{\ell}}
        \right),
        \;
        \frac{\partial\mathbf{c}}{\partial G}
        \left(
            \frac{\partial G}{\partial\boldsymbol{\Sigma}}
            :
            \frac{\partial\boldsymbol{\Sigma}}
            {\partial\mathbf{q}}
        \right)
    \right],
\end{aligned}
\label{eq:shape_color_gradient}
\end{equation}
where $G$ denotes the projected Gaussian kernel value at the current pixel, and $:$ denotes double contraction over the covariance indices.

Under fixed depth ordering and fixed contributions from the
other Gaussians, $\mathbf{c}$ is affine in the Gaussian weight $G$, such that
$\partial^{2}\mathbf{c}/\partial G^{2}=0$. Since $\mathbf{c}$ is vector-valued, the following second-order color derivative is evaluated channel-wise:
\begin{equation}
\begin{aligned}
    \frac{\partial^{2}\mathbf{c}}
    {\partial\boldsymbol{\theta}_{s}^{2}}
    =
    \frac{\partial\mathbf{c}}
    {\partial G}
    \Bigg[
        &
        \left(
            \frac{\partial\boldsymbol{\Sigma}}
            {\partial\boldsymbol{\theta}_{s}}
        \right)^{\top}
        :
        \frac{\partial^{2}G}
        {\partial\boldsymbol{\Sigma}^{2}}
        :
        \frac{\partial\boldsymbol{\Sigma}}
        {\partial\boldsymbol{\theta}_{s}}+
        \frac{\partial G}
        {\partial\boldsymbol{\Sigma}}
        :
        \frac{\partial^{2}\boldsymbol{\Sigma}}
        {\partial\boldsymbol{\theta}_{s}^{2}}
    \Bigg].
\end{aligned}
\label{eq:shape_color_hessian}
\end{equation}
Here,
$\partial^{2}\boldsymbol{\Sigma}/
\partial\boldsymbol{\theta}_{s}^{2}$
contains the scale, rotation, and mixed derivatives.

\paragraph{Color block solve.}
During the color solve, the geometry, opacity, and temporal activation
of each Gaussian are held fixed. We optimize its complete
spherical-harmonic coefficients:
\begin{equation}
    \boldsymbol{\theta}_{c}
    =
    \mathbf{C}
    \in\mathbb{R}^{3M},
\end{equation}
where $\mathbf{C}$ stacks the $M$ spherical-harmonic coefficients of
the three color channels. 
With the viewing direction fixed, the spherical-harmonic basis
$\mathbf{B}\in\mathbb{R}^{M}$ is constant. The Jacobian of the rasterized color with
respect to $\mathbf{C}$ is:
\begin{equation}
    \frac{\partial\mathbf{c}}
    {\partial\mathbf{C}}
    =
    w
    \left(
        \mathbf{I}_{3}\otimes\mathbf{B}^{\top}
    \right)
    \in\mathbb{R}^{3\times3M},
\label{eq:color_jacobian}
\end{equation}
where $w=\alpha_i\prod_{j=1}^{i-1}(1-\alpha_j)$ denotes the
alpha-compositing weight of the current Gaussian, $\mathbf{I}_{3}$ is the $3\times3$ identity matrix and $\otimes$ denotes the Kronecker product.
Since this Jacobian is independent of $\mathbf{C}$, the corresponding
renderer-side second-order derivative vanishes:
\begin{equation}
    \frac{\partial^{2}\mathbf{c}}
    {\partial\mathbf{C}^{2}}
    =
    \mathbf{0}.
\label{eq:color_second_derivative}
\end{equation}
Consequently, the color-block Newton system is constructed solely
from the first-order Jacobian.

\subsection{Spatio-Temporal Selected-Tile Supervision}

As discussed in 3DGS$^2$~\cite{lan20253dgs2}, stochastic
second-order optimization based on a single observation is prone to
overshoot. To mitigate spatial and temporal overshoot in dynamic
scenes, we augment the current primary target with spatially
neighboring views and temporally neighboring frames, collectively
referred to as secondary targets. However, densely rendering all
secondary targets and accumulating their second-order statistics
incur substantial computational overhead.

The secondary targets provide complementary constraints for the
high-error regions of the primary target.  We partition each target
image into non-overlapping $16\times16$ pixel tiles and compute the
average RGB reconstruction error of each tile:
\begin{equation}
E_o(\beta)
=
\frac{1}{|\mathcal{P}_{o}(\beta)|}
\sum_{p\in\mathcal{P}_{o}(\beta)}
\left\|
\mathbf{c}_{p}
-
\mathbf{c}_{p}^{\mathrm{gt}}
\right\|_{2}^{2},
\label{eq:primary_tile_error}
\end{equation}
where $o$ indexes the primary target, $\mathcal{B}_o$ denotes the set
of all tiles, $\beta\in\mathcal{B}_o$ denotes one tile, and
$\mathcal{P}_o(\beta)$ denotes its pixels. We select the
$\lceil r_o|\mathcal{B}_o|\rceil$ tiles with the largest errors to
form $\mathcal{E}_o$, where $r_o$ is the selection ratio.

To localize the corresponding regions across viewpoints and
timestamps, we first identify the Gaussians most relevant to the
selected high-error tiles. For Gaussian $k$, its tile-level relevance
score is defined as:
{\small
\begin{equation}
A_{o,k}
=
\sum_{\beta\in\mathcal{E}_o}
\frac{E_o(\beta)}{|\mathcal{P}_o(\beta)|}
\sum_{p\in\mathcal{P}_o(\beta)}
\alpha_{o,k}(p)
\prod_{j<k}
\left(
1-\alpha_{o,j}(p)
\right),
\label{eq:primary_tile_gaussian_relevance}
\end{equation}
}
where the inner term denotes the average alpha-compositing
contribution of Gaussian $k$ to tile $\beta$. We select the Gaussians with the largest $A_{o,k}$ and denote their index set by $\mathcal{A}_o$. These Gaussians are then projected into the secondary targets to identify the corresponding candidate regions.

For spatially neighboring views and temporally neighboring frames
indexed by $u$, we evaluate the selected Gaussians at the corresponding
timestamp $t_u$ and project their elliptical footprints onto the image
plane. The intersected tiles constitute the candidate set:
\begin{equation}
\mathcal{C}_u
=
\bigcup_{k\in\mathcal{A}_o}
\Phi_u
\left(
\Pi_u
\left(
\mathbf{X}_{t_u,k},
\boldsymbol{\Sigma}_{u,k}
\right)
\right),
\label{eq:secondary_candidate_tiles}
\end{equation}
where $\Pi_u(\cdot)$ denotes the Gaussian footprint projected onto
view or frame $u$, and $\Phi_u(\cdot)$ returns the tiles intersected
by this footprint. We compute $E_u(\beta)$ for each
$\beta\in\mathcal{C}_u$ following
Eq.~\eqref{eq:primary_tile_error}, and retain the
$\min\{|\mathcal{C}_u|,\lceil r_u|\mathcal{B}_u|\rceil\}$ tiles with
the largest errors to form the selected tile set $\mathcal{E}_u$.

The selected tiles in the spatially neighboring views and temporally
neighboring frames provide complementary constraints for the primary
target. 
For each parameter block $b$, we minimize:
\begin{equation}
L_o+\sum_{u\in\mathcal{N}_o}
\lambda_u L_u(\mathcal{E}_u),
\label{eq:selected_tile_complementary_loss}
\end{equation}
where $\mathcal{N}_o$ denotes the spatially neighboring views and
temporally neighboring frames of the primary target $o$, and
$L_u(\mathcal{E}_u)$ is evaluated only on the selected tiles
$\mathcal{E}_u$.

\subsection{Contribution-Aware Density Control}

To maintain a compact Gaussian representation, we further reuse the
error-aware Gaussian contribution from the selected high-error tiles
for density control. Unlike FastGS~\cite{ren2026fastgs}, which
uniformly counts high-error pixels within the projected Gaussian
footprint, we measure the actual alpha-compositing contribution of
each Gaussian to the under-reconstructed regions.

For the primary observations $\mathcal{O}_m$ accumulated between two
density-control steps, the contribution score of Gaussian $k$ is
defined as:
\begin{equation}
s_k^{(m)}
=
\frac{1}{|\mathcal{O}_m|}
\sum_{o\in\mathcal{O}_m}
A_{o,k},
\label{eq:contribution_score}
\end{equation}
where $A_{o,k}$ is the error-weighted Gaussian contribution defined in
Eq.~\eqref{eq:primary_tile_gaussian_relevance}.

A high $s_k^{(m)}$ indicates that Gaussian $k$ consistently contributes
to high-error regions. Therefore, Gaussians with high
$s_k^{(m)}$ and large screen-space gradients are densified, where
small Gaussians are cloned and large Gaussians are split. Conversely,
Gaussians with low contribution scores are considered redundant.
Combined with Gaussian age and persistent low-opacity states, we
remove mature Gaussians that remain ineffective during optimization.

\begin{table*}[t]
\centering
\begingroup
\fontsize{8}{9.2}\selectfont
\renewcommand{\arraystretch}{1}
\setlength{\aboverulesep}{1pt}
\setlength{\belowrulesep}{1pt}
\setlength{\tabcolsep}{0.25pt}
\newcommand{\cmpSub}[1]{\textsubscript{\fontsize{7.2}{8}\selectfont #1}}
\newcommand{\cmpMetrics}{%
  PSNR$\uparrow$ & SSIM\cmpSub{2}$\uparrow$ & LPIPS$\downarrow$ &
  Time$\downarrow$ & FPS$\uparrow$ & $N$\cmpSub{GS}$\downarrow$}
\begin{tabular*}{\textwidth}{@{\extracolsep{\fill}}l*{6}{c}
  @{\hspace{3.4pt}}*{6}{c}@{\hspace{3.4pt}}*{6}{c}@{}}
\toprule
& \multicolumn{6}{c}{Neural3DV}
& \multicolumn{6}{c}{Meeting Room}
& \multicolumn{6}{c}{SelfCap} \\
\cmidrule(l{1pt}r{1pt}){2-7}\cmidrule(l{1pt}r{1pt}){8-13}\cmidrule(l{1pt}){14-19}
Method & \cmpMetrics & \cmpMetrics & \cmpMetrics \\
\midrule
FastGS
& 30.81 & 0.969 & 0.204 & 739.58 & \underline{252} & 10.500
& 30.90 & 0.973 & 0.280 & 678.69 & \underline{286} & 12.513
& 24.93 & 0.910 & 0.251 & 151.00 & \underline{206} & 18.480 \\
IGS
& 31.15 & 0.945 & 0.086 & \underline{22.50} & 204 & \textbf{0.152}
& 30.13 & 0.942 & 0.251 & 30.18 & 262 & \textbf{0.041}
& 24.70 & 0.792 & 0.302 & \underline{26.80} & 172 & \textbf{0.312} \\
FastGS-D3DGS
& 31.19 & 0.965 & 0.141 & 56.19 & 99 & \underline{0.619}
& 31.61 & 0.974 & 0.246 & 25.51 & 143 & 1.049
& 25.40 & 0.928 & 0.231 & 51.98 & 33 & \underline{0.356} \\
Deformable-3DGS
& 31.15 & 0.970 & 0.049 & 71.54 & 29 & 0.932
& 31.22 & 0.972 & 0.252 & 51.04 & 48 & 1.430
& 25.85 & 0.920 & 0.312 & 92.16 & 10 & 0.599 \\
TAD-GS
& 30.43 & 0.965 & 0.169 & 67.73 & 78 & 1.094
& \underline{32.38} & \underline{0.978} & 0.245
& \underline{22.67} & 107 & \underline{0.711}
& 26.91 & 0.939 & 0.236 & 28.81 & 57 & 1.429 \\
Instant4D
& 30.48 & 0.961 & 0.197 & 43.14 & 174 & 4.072
& 31.46 & 0.974 & 0.273 & 64.02 & 194 & 4.570
& 24.28 & 0.907 & 0.306 & 40.48 & 131 & 5.186 \\
4DGS
& 32.01 & 0.972 & 0.055 & 187.70 & 69 & 3.463
& 29.68 & 0.970 & 0.275 & 112.40 & 96 & 3.620
& 25.86 & 0.923 & 0.245 & 112.15 & 57 & 6.420 \\
FreeTimeGS
& 33.19 & 0.974 & 0.036 & 60.02 & 186 & 1.060
& 30.99 & 0.970 & \underline{0.242} & 48.92 & 169 & 4.000
& 27.50 & 0.951 & 0.201 & 73.60 & 121 & 1.220 \\
SharpTimeGS
& \textbf{33.57} & \underline{0.977} & \textbf{0.031}
& 48.83 & 192 & 5.149
& 32.32 & 0.974 & 0.244 & 40.37 & 196 & 4.646
& \textbf{28.14} & \textbf{0.960} & \textbf{0.192}
& 45.98 & 128 & 3.489 \\
\midrule
Ours
& \underline{33.27} & \textbf{0.978} & \underline{0.033}
& \textbf{7.81} & \textbf{450} & 0.640
& \textbf{32.47} & \textbf{0.980} & \textbf{0.219}
& \textbf{6.88} & \textbf{514} & 0.974
& \underline{28.02} & \underline{0.956} & \underline{0.196}
& \textbf{8.20} & \textbf{380} & 0.390 \\
\bottomrule
\end{tabular*}
\par
\endgroup
\caption{Quantitative comparison on the Neural3DV, Meeting Room, and SelfCap datasets. We report PSNR, SSIM\textsubscript{\fontsize{7.5}{9}\selectfont 2}, LPIPS, training time (minutes), rendering FPS, and the number of Gaussians $N$\textsubscript{\fontsize{7.5}{9}\selectfont GS} (millions). Bold and underlined values indicate the best and second-best results in each column, respectively.}
\label{tab:comparison}
\end{table*}
\begin{figure*}
    \centering
    \includegraphics[width=0.95\linewidth]{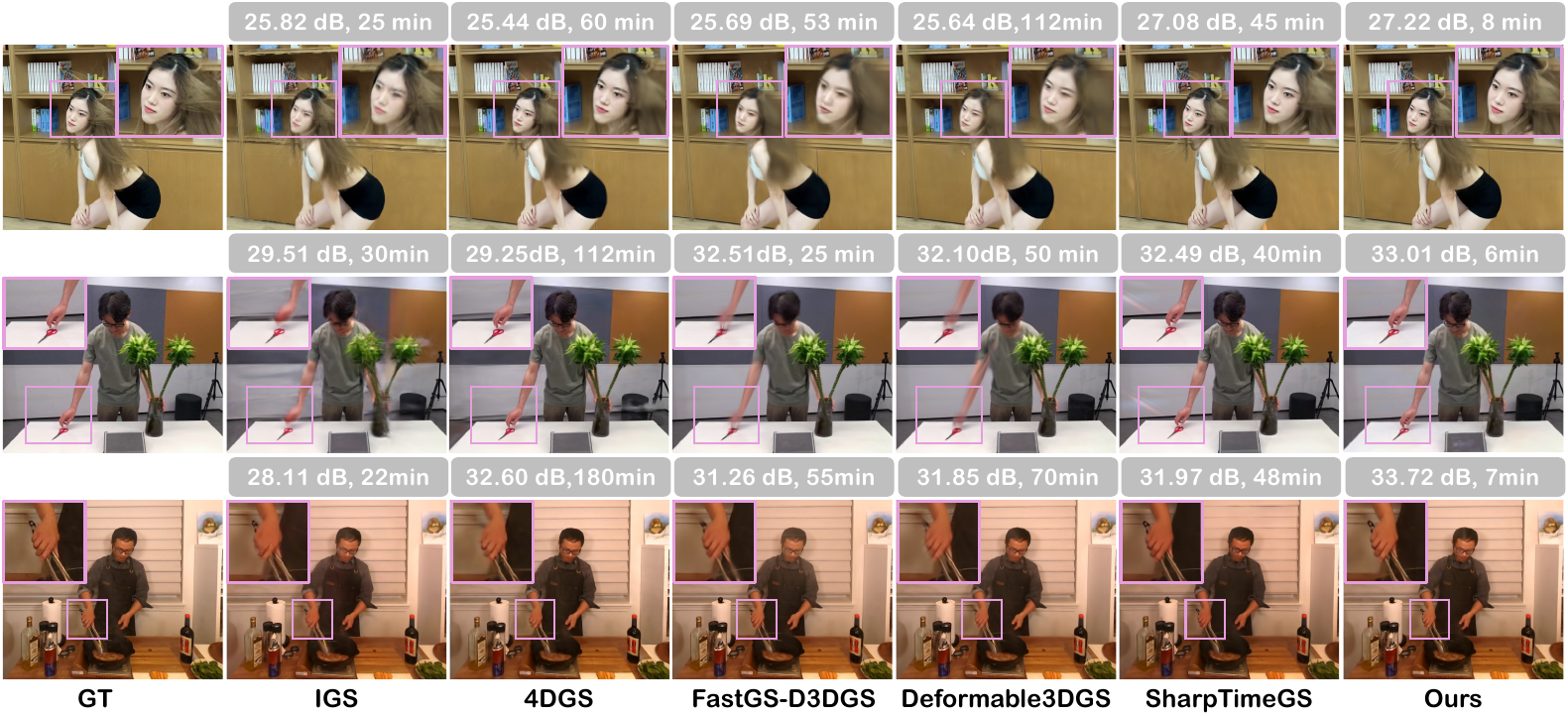}
    \caption{Qualitative comparisons on the SelfCap, Meeting Room, and Neural3DV datasets. The PSNR and training time for the corresponding scene are reported above each test-view rendering.}
    \label{fig:com}
\end{figure*}

\section{Experimental Results}

\subsection{Implementation Details}
To ensure a fair comparison and accommodate methods~\cite{yang2024deformable,yang2024real} whose memory consumption exceeds 24 GB, all experiments are conducted on a single NVIDIA A100 GPU with 80 GB of memory, using the official implementations of all comparison methods.
To reduce preprocessing time, we employ the feed-forward VGGT~\cite{wang2025vggt} model for point-cloud initialization, with an average processing speed of approximately 5 FPS. 
We use zeroth-order spherical harmonics ($M=1$) for color representation.

\subsubsection{Datasets.}
We evaluate our method on three dynamic scene benchmarks: Neural3DV~\cite{li2022neural}, Meeting Room~\cite{meetingroom}, and SelfCap~\cite{wang2025freetimegs}. Neural3DV includes six indoor scenes captured by 19--21 synchronized cameras at $1352 \times 1014$ and 30 FPS, using the first 300 frames per scene following~\cite{igs}. Meeting Room contains three dynamic scenes captured by 13 cameras at $1280 \times 720$ with 300 frames each. SelfCap features fast, complex motions, and we evaluate on six 60-frame scenes following~\cite{wang2025freetimegs}. All images are downsampled by $2\times$, except \textit{bike}, which keeps its original resolution.

\subsubsection{Metrics.}
We evaluate rendering quality using three widely adopted image-based metrics: Peak Signal-to-Noise Ratio (PSNR), Structural Similarity Index (SSIM$_{2}$)~\cite{wang2004image}, and Learned Perceptual Image Patch Similarity (LPIPS)~\cite{zhang2018the}. We further assess training efficiency and model compactness by reporting the total training time (in minutes), the rendering speed (FPS), and the number of Gaussians ($N_{\mathrm{GS}}$, in millions).

\subsection{Comparison with Optimization Methods}
\subsubsection{Baselines.}
We compare against accelerated 3DGS methods FastGS~\cite{ren2026fastgs} and streaming IGS~\cite{igs}, five 4DGS methods including 4DGS~\cite{yang2024real}, FreeTimeGS~\cite{wang2025freetimegs}, SharpTimeGS~\cite{liao2026sharptimegs}, Deformable-3DGS~\cite{yang2024deformable}, and TAD-GS~\cite{tasgs}, and accelerated 4DGS methods Instant4D~\cite{luo2026instant4d} and FastGS-D3DGS~\cite{ren2026fastgs}, which adapts FastGS to Deformable-3DGS.

\subsubsection{Quantitative Evaluation.}
As shown in Tab.~\ref{tab:comparison}, our method achieves the shortest training time and the highest rendering speed on all three
datasets while maintaining competitive reconstruction quality. 
Compared with SharpTimeGS, our method provides $6.25\times$,
$5.87\times$, and $5.61\times$ training speedups on Neural3DV,
Meeting Room, and SelfCap, respectively. 
In particular, on Meeting Room, our method also achieves the best PSNR, SSIM$_{2}$, and LPIPS.
On the Neural3DV and SelfCap datasets, it remains within only 0.30 dB and 0.12 dB of the best PSNR, respectively, while substantially reducing the training cost.
Moreover, our method uses 0.640M, 0.974M, and 0.390M Gaussians on the three datasets, respectively, substantially fewer than SharpTimeGS.
\subsubsection{Qualitative Evaluation.}
Fig.~\ref{fig:com} presents qualitative comparisons
across datasets. Despite the shorter training time,
Our method preserves some fine structures and local details
comparable to or better than prior optimization methods. This mainly benefits from our contribution-guided densification and
pruning strategies, which preserve challenging regions while removing redundant Gaussians, thereby maintaining high rendering quality with reduced computational cost.

\subsection{Ablation Study}

We conduct ablation studies on the SelfCap dataset to evaluate the contribution of each component in our method. 

\begin{table}[t]
\centering
\begingroup
\fontsize{8}{9.2}\selectfont
\renewcommand{\arraystretch}{1}
\setlength{\aboverulesep}{1pt}
\setlength{\belowrulesep}{1pt}
\setlength{\tabcolsep}{0.5pt}
\begin{tabular*}{\columnwidth}{@{\extracolsep{\fill}}lccccc@{}}
\toprule
Method & Time$\downarrow$
& $N$\textsubscript{\fontsize{7.2}{8}\selectfont GS}$\downarrow$
& PSNR$\uparrow$ & SSIM\textsubscript{\fontsize{7.2}{8}\selectfont 2}$\uparrow$ & LPIPS$\downarrow$ \\
\midrule
Baseline             & 40.35 & 2.73M & 28.01 & 0.949 & 0.203 \\
+ Block Newton       & 26.33 & 2.88M & \textbf{28.17} & 0.959 & 0.213 \\
+ Err-STS            & 16.60 & 3.16M & 27.05 & 0.926 & 0.230 \\
\textbf{+ CA-D\&P (Full)}
& \textbf{8.20} & \textbf{0.39M} & 28.02 & 0.956 & \textbf{0.196} \\
\midrule
Block Newton\,$\rightarrow$\,Adam
& 23.90 & 0.41M & 27.71 & 0.937 & 0.206 \\
Block Newton\,$\rightarrow$\,Per-Attr. Newton
& 10.65 & 0.42M & 27.47 & 0.928 & 0.224 \\
\midrule
Err-STS\,$\rightarrow$\,Full Images & 13.18 & 0.87M & 28.10 & \textbf{0.960} & 0.204 \\
Err-STS\,$\rightarrow$\,Rand. Tiles &  9.18 & 0.85M & 27.68 & 0.924 & 0.231 \\
Err-STS\,$\rightarrow$\,TurboGS     &  9.04 & 0.64M & 27.83 & 0.913 & 0.249 \\
\midrule
CA-D\&P\,$\rightarrow$\,FastGS      &  8.66 & 0.41M & 27.92 & 0.943 & 0.201 \\
\bottomrule
\end{tabular*}
\par
\endgroup
\caption{\textbf{Ablation studies of the proposed components of Fast4DGS.}
The first four rows progressively introduce block Newton,
error-guided selected-tile supervision \mbox{(Err-STS)}, and contribution-aware
densification and pruning \mbox{(CA-D\&P)}, while the remaining rows evaluate
\mbox{alternative designs.}}
\label{tab:fast4dgs_ablation}
\end{table}

\paragraph{Optimization Strategy.}
\begin{figure}
    \centering
    \includegraphics[width=\linewidth]{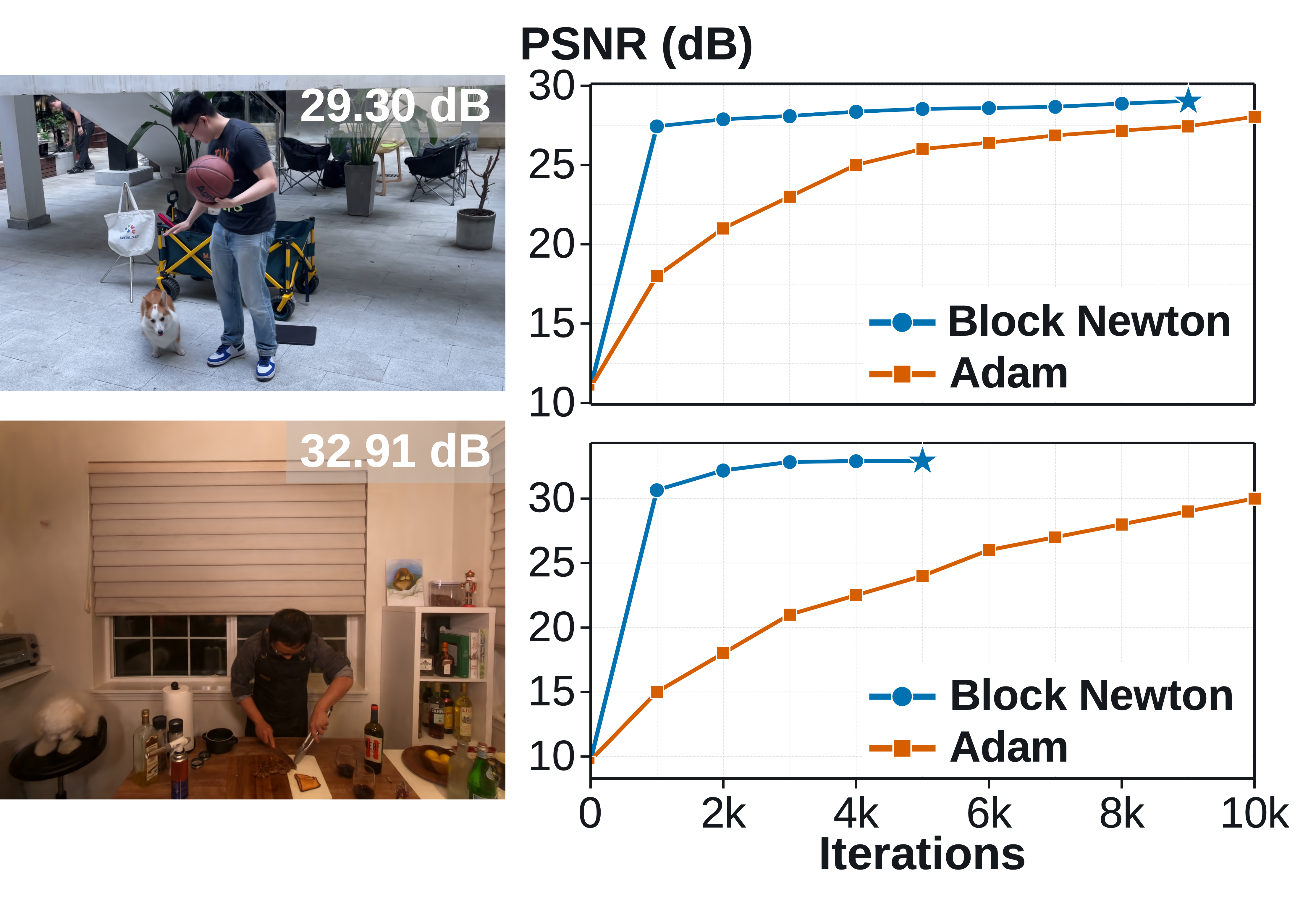}
    \caption{\textbf{PSNR evolution during training with Block Newton and Adam.} Compared with Adam, our Block Newton updates achieve substantially faster convergence across most scenes. The corresponding test-view renderings are shown alongside the curves.}
    \label{fig:optimization_convergence}
\end{figure}
As shown in Tab.~\ref{tab:fast4dgs_ablation}, introducing block Newton reduces the training time from 40.35 min to 26.33 min, yielding a $1.53\times$ speedup. Meanwhile, PSNR and SSIM$_{2}$ increase from 28.01 and 0.949 to 28.17 and 0.959, respectively. 
Although LPIPS slightly increases, the overall quality remains comparable, and this minor fluctuation may arise because perceptual similarity is not explicitly modeled in the Newton system.
These results indicate that the Hessian block-wise update substantially improves convergence efficiency without sacrificing overall reconstruction fidelity.
Fig.~\ref{fig:optimization_convergence} compares Adam with its Block Newton replacement. Block Newton reaches the PSNR attained by Adam using substantially fewer iterations and achieves comparable or higher final PSNR in both representative scenes, demonstrating faster iteration convergence. 
As shown in Tab.~\ref{tab:fast4dgs_ablation} (rows 4--6), replacing Block Newton with Adam increases training time from 8.20 to 23.90 min, while switching to per-attribute Newton increases training time and degrades quality.

\paragraph{Selected Tiled Strategies.}
As shown in Tab.~\ref{tab:fast4dgs_ablation}, building upon block Newton, under the same multi-view supervision framework, we replace full-image supervision on neighboring views with error-guided selected-tile supervision (Err-STS), reducing the training time from 26.33 to 16.60 minutes. 
With CA-D\&P enabled in the full model, replacing Err-STS with full-image supervision increases training time to 13.18 minutes (vs.\ 8.20 minutes) without noticeable quality gains, whereas random tile sampling takes similar time but clearly degrades reconstruction quality. 
Replacing Err-STS with TurboGS's tile selection also raises training time from 8.20 to 9.04 minutes and degrades rendering quality.
Overall, Err-STS maintains multi-view constraints while targeting high-error regions, cutting redundant computation and improving efficiency.

\paragraph{Gaussian Density Control Strategy.} 
Replacing baseline density control with our contribution-aware densification and pruning strategy (CA-D\&P) cuts training time from 16.60 to 8.20 minutes and Gaussian count from 3.16M to 0.39M, while improving all rendering metrics. 
Switching from CA-D\&P to FastGS's densification and pruning~\cite{ren2026fastgs} slightly increases training time and Gaussian count while degrading rendering quality.
This shows that CA-D\&P retains high-contribution Gaussians and prunes redundant ones.

\begin{table}[t]
\centering
\begingroup
\normalsize
\renewcommand{\arraystretch}{0.87}
\setlength{\aboverulesep}{0.7pt}
\setlength{\belowrulesep}{0.7pt}
\setlength{\tabcolsep}{2pt}
\begin{tabular*}{\columnwidth}{@{\extracolsep{\fill}}cccccc@{}}
\toprule
\# Targets & PSNR$\uparrow$
& SSIM\textsubscript{\fontsize{7.5}{9}\selectfont 2}$\uparrow$
& LPIPS$\downarrow$ & Time$\downarrow$ & Iterations \\
\midrule
0  & 26.07 & 0.918 & 0.271 & 25.04 & 30000 \\
4  & 27.64 & 0.923 & 0.240 & 18.52 & 20000 \\
8  & 28.02 & 0.956 & 0.196 &  8.20 & 10000 \\
16 & 28.16 & 0.959 & 0.189 & 13.05 &  6000 \\
\bottomrule
\end{tabular*}
\par
\endgroup
\caption{\textbf{Effect of the number of secondary targets.}
We report the final reconstruction quality on the SelfCap dataset
using different numbers of spatio-temporal neighboring views.}
\label{tab:number_secondary_targets}
\end{table}

\paragraph{Trade off of Secondary Target.}
The loss on secondary targets (Eq.~\ref{eq:selected_tile_complementary_loss}) mitigates Newton overshooting, though adding targets increases gradient and Hessian overhead. As shown in Tab.~\ref{tab:number_secondary_targets}, increasing secondary targets from 0 to 4, 8, and 16 reduces convergence iterations from 30,000 to 20,000, 10,000, and 6,000, respectively. Using 8 targets consistently improves all rendering metrics and cuts training time from 25.04 to 8.2 minutes, whereas increasing to 16 brings only marginal gains while raising training time to 13.05 minutes. Thus, we adopt 8 secondary targets in all experiments.

\section{Conclusion}
We presented Fast4DGS, a structure-aware second-order framework accelerating 4D Gaussian Splatting. Fast4DGS exploits per-Gaussian Hessian structure to solve local Newton systems over motion, shape, and color blocks without forming the global Hessian. Selected-tile supervision across neighboring views and frames stabilizes stochastic Newton updates while avoiding dense rendering. Our contribution-aware density control reuses error-weighted statistics to densify under-reconstructed regions and prune low-contribution Gaussians. Benchmark experiments show a $5\times$ speedup over prior methods with competitive rendering quality.

\section*{Acknowledgments}
This work was jointly supported by the National Natural Science Foundation of China (NSFC) under Grants 62077026 and 62125107 and the Open Research Project of the Laboratory of Artificial Intelligence and New Forms of Education, CCNU (No. AIEL26C08).

\bibliography{aaai2027}

\clearpage
\appendix

\section{Analytic Derivatives of the Color Loss}
\label{sec:supp_ssim} 
The Color Loss is
\begin{equation}
    {L}
    =
    \lambda_{2}{L}_{2}
    +
    \lambda_{\mathrm{S}}{L}_{\mathrm{S}},
    \label{eq:image_loss}
\end{equation}
where $L_{2}$ is the mean squared reconstruction loss and
${L}_{\mathrm{S}}$ is the SSIM loss. 

Let $N_{\mathcal{P}} = 3|\mathcal{P}|$ denote the total number
of supervised scalar color values.
The first- and second-order derivatives of the two loss terms
with respect to the rasterized RGB color $\mathbf{c}_p$
are given by
\begin{equation}
    \frac{\partial L_{2}}
    {\partial\mathbf{c}_{p}}
    =
    \frac{2}{N_{\mathcal{P}}}
    \left(
        \mathbf{c}_{p}
        -
        \mathbf{c}_{p}^{\mathrm{gt}}
    \right),
    \frac{\partial^{2}L_{2}}
    {\partial\mathbf{c}_{p}
     \partial\mathbf{c}_{p}^{\top}}
    =
    \frac{2}{N_{\mathcal{P}}}
    \operatorname{Id}_{3},
    \label{eq:l2_color_derivatives}
\end{equation}

\begin{equation}
    \frac{\partial L_{S}}
    {\partial \mathbf{c}_{p}}
    =
    \frac{1}{N_{\mathcal{P}}}
    \sum_{\substack{
        q\in\mathcal{P}\\
        p\in\mathcal{W}_{q}
    }}
    \frac{
        \partial f_{S}(q)
    }{
        \partial \mathbf{c}_{p}
    },
    \label{eq:ssim_color_gradient}
\end{equation}
\begin{equation}
    \frac{\partial^{2}L_{S}}
    {\partial \mathbf{c}_{p}
     \partial \mathbf{c}_{p}^{\top}}
    =
    \frac{1}{N_{\mathcal{P}}}
    \sum_{\substack{
        q\in\mathcal{P}\\
        p\in\mathcal{W}_{q}
    }}
    \frac{
        \partial^{2} f_{S}(q)
    }{
        \partial \mathbf{c}_{p}
        \partial \mathbf{c}_{p}^{\top}
    }.
    \label{eq:ssim_color_hessian}
\end{equation}
where $\mathcal{W}_{q}$ denote the SSIM window centered at pixel $q$,
and let $f_{S}(q)$ denote the corresponding RGB SSIM loss. Since a
pixel $p$ may contribute to multiple overlapping SSIM windows, the
first- and second-order derivatives with respect to its rasterized RGB color $\mathbf{c}_{p}$, $N_{\mathcal{P}}=3|\mathcal{P}|$ denote the number of supervised scalar color values.

Let $\mathcal{W}_{q}$ denote the $W\times H$ Gaussian window centered
at pixel $q$, and let $\mathbf{c}_{p}\in\mathbb{R}^{3}$ denote the
rasterized RGB color of pixel $p\in\mathcal{W}_{q}$. The window-wise
SSIM loss is decomposed into the three color channels:
\begin{equation}
    f_{S}(q)
    =
    f_{S,R}(q)
    +
    f_{S,G}(q)
    +
    f_{S,B}(q).
    \label{eq:supp_ssim_rgb}
\end{equation}

For a color channel $\chi\in\{R,G,B\}$, let $\mu$ and
$\mu^{\mathrm{gt}}$ denote the Gaussian-weighted means of the
predicted and ground-truth colors in $\mathcal{W}_{q}$, respectively.
Similarly, let $\rho$ and $\rho^{\mathrm{gt}}$ denote their weighted
variances, and let $\widetilde{\rho}$ denote their weighted
covariance. The channel-wise SSIM score is
\begin{equation}
    s_{S,\chi}(q)
    =
    \frac{
        \left(
            2\mu\mu^{\mathrm{gt}}+C_{1}
        \right)
        \left(
            2\widetilde{\rho}+C_{2}
        \right)
    }{
        \left(
            \mu^{2}
            +
            (\mu^{\mathrm{gt}})^{2}
            +
            C_{1}
        \right)
        \left(
            \rho
            +
            \rho^{\mathrm{gt}}
            +
            C_{2}
        \right)
    },
    \label{eq:supp_ssim_score}
\end{equation}
and the corresponding loss is
\begin{equation}
    f_{S,\chi}(q)
    =
    1-s_{S,\chi}(q).
    \label{eq:supp_ssim_channel_loss}
\end{equation}
We use $C_{1}=0.01^{2}$, $C_{2}=0.03^{2}$, and $W=H=11$.

For compactness, we define
\begin{equation}
\begin{aligned}
    f_{0}
    &=
    2\mu\mu^{\mathrm{gt}}+C_{1},
    &
    f_{1}
    &=
    2\widetilde{\rho}+C_{2},
    \\
    f_{2}
    &=
    \mu^{2}
    +
    (\mu^{\mathrm{gt}})^{2}
    +
    C_{1},
    &
    f_{3}
    &=
    \rho
    +
    \rho^{\mathrm{gt}}
    +
    C_{2},
\end{aligned}
\label{eq:supp_ssim_f_terms}
\end{equation}
such that
\begin{equation}
    s_{S,\chi}(q)
    =
    \frac{f_{0}f_{1}}{f_{2}f_{3}}.
\end{equation}
For pixel $p\in\mathcal{W}_{q}$, the first derivatives of these
terms with respect to $c_{p,\chi}$ are
\begin{equation}
\begin{aligned}
    g_{0}
    &=
    \frac{\partial f_{0}}
    {\partial c_{p,\chi}}
    =
    2w_{q,p}\mu^{\mathrm{gt}},
    \\
    g_{1}
    &=
    \frac{\partial f_{1}}
    {\partial c_{p,\chi}}
    =
    2w_{q,p}
    \left(
        c_{p,\chi}^{\mathrm{gt}}
        -
        \mu^{\mathrm{gt}}
    \right),
    \\
    g_{2}
    &=
    \frac{\partial f_{2}}
    {\partial c_{p,\chi}}
    =
    2w_{q,p}\mu,
    \\
    g_{3}
    &=
    \frac{\partial f_{3}}
    {\partial c_{p,\chi}}
    =
    2w_{q,p}
    \left(
        c_{p,\chi}
        -
        \mu
    \right).
\end{aligned}
\label{eq:supp_ssim_g_terms}
\end{equation}
Defining
\begin{equation}
    \eta_{p,\chi}^{q}
    =
    \frac{g_{0}}{f_{0}}
    +
    \frac{g_{1}}{f_{1}}
    -
    \frac{g_{2}}{f_{2}}
    -
    \frac{g_{3}}{f_{3}},
    \label{eq:supp_ssim_eta}
\end{equation}
the first derivative of the channel-wise SSIM loss is
\begin{equation}
    \frac{\partial f_{S,\chi}(q)}
    {\partial c_{p,\chi}}
    =
    -
    s_{S,\chi}(q)
    \eta_{p,\chi}^{q}.
    \label{eq:supp_ssim_channel_gradient}
\end{equation}
The nonzero second derivatives of the intermediate terms are
\begin{equation}
    h_{2}
    =
    \frac{\partial^{2}f_{2}}
    {\partial c_{p,\chi}^{2}}
    =
    2w_{q,p}^{2},
    \qquad
    h_{3}
    =
    \frac{\partial^{2}f_{3}}
    {\partial c_{p,\chi}^{2}}
    =
    2w_{q,p}
    \left(
        1-w_{q,p}
    \right),
\end{equation}
while $h_{0}=h_{1}=0$. Therefore,
\begin{equation}
\begin{aligned}
    \frac{\partial^{2}f_{S,\chi}(q)}
    {\partial c_{p,\chi}^{2}}
    =
    -s_{S,\chi}(q)
    \Bigg[
        &\left(
            \eta_{p,\chi}^{q}
        \right)^{2}
        -
        \left(
            \frac{g_{0}}{f_{0}}
        \right)^{2}
        -
        \left(
            \frac{g_{1}}{f_{1}}
        \right)^{2}
        \\
        &-
        \frac{h_{2}}{f_{2}}
        +
        \left(
            \frac{g_{2}}{f_{2}}
        \right)^{2}
        -
        \frac{h_{3}}{f_{3}}
        +
        \left(
            \frac{g_{3}}{f_{3}}
        \right)^{2}
    \Bigg].
\end{aligned}
\label{eq:supp_ssim_channel_hessian}
\end{equation}
Since the three color channels are evaluated independently, the
window-wise RGB gradient is
\begin{equation}
    \frac{\partial f_{S}(q)}
    {\partial\mathbf{c}_{p}}
    =
    \begin{bmatrix}
        \dfrac{\partial f_{S,R}(q)}
        {\partial c_{p,R}}
        \\[4pt]
        \dfrac{\partial f_{S,G}(q)}
        {\partial c_{p,G}}
        \\[4pt]
        \dfrac{\partial f_{S,B}(q)}
        {\partial c_{p,B}}
    \end{bmatrix},
    \label{eq:supp_ssim_rgb_gradient}
\end{equation}
and its same-pixel Hessian is
\begin{equation}
    \frac{\partial^{2}f_{S}(q)}
    {\partial\mathbf{c}_{p}
     \partial\mathbf{c}_{p}^{\top}}
    =
    \operatorname{diag}
    \left(
        \frac{\partial^{2}f_{S,R}(q)}
        {\partial c_{p,R}^{2}},
        \frac{\partial^{2}f_{S,G}(q)}
        {\partial c_{p,G}^{2}},
        \frac{\partial^{2}f_{S,B}(q)}
        {\partial c_{p,B}^{2}}
    \right).
    \label{eq:supp_ssim_rgb_hessian}
\end{equation}

\section{Analytic Derivatives of the Gaussian Blocks}
\label{sec:supp_block_derivatives}

For readability, we omit the Gaussian index throughout this section.
First-order derivatives are written for the RGB color
$\mathbf{c}\in\mathbb{R}^{3}$, whereas second-order derivatives are
evaluated for an individual color channel $c_{\chi}$.

\subsection{Motion Block Derivatives}
\label{sec:supp_motion_derivatives}

The remaining Gaussian attributes are held fixed during the motion
solve. For compactness, we define
\begin{equation}
    d=t-T,
    \qquad
    \nu=\sigma_t^2=\exp(2s_t),
    \qquad
    \kappa=\frac{2}{1+\nu}.
\label{eq:supp_motion_auxiliary_variables}
\end{equation}
The first- and second-order derivatives of the motion coefficient with
respect to the raw temporal scale $s_t$ are
\begin{equation}
\begin{aligned}
    \kappa_s
    &:=
    \frac{\partial\kappa}{\partial s_t}
    =
    -\frac{4\nu}{(1+\nu)^2},
    \\
    \kappa_{ss}
    &:=
    \frac{\partial^2\kappa}{\partial s_t^2}
    =
    \frac{8\nu(\nu-1)}{(1+\nu)^3}.
\end{aligned}
\label{eq:supp_motion_kappa_derivatives}
\end{equation}

The Jacobian of the effective rendering state with respect to the
motion block is
\small{
\begin{equation}
\begin{aligned}
    \mathbf{J}_m
    &:=
    \frac{\partial\mathbf{z}_m}
    {\partial\boldsymbol{\theta}_m}
    \\
    &=
    \begin{bmatrix}
        \mathbf{I}_3
        &
        \kappa d\mathbf{I}_3
        &
        -\kappa\mathbf{v}
        &
        d\kappa_s\mathbf{v}
        &
        \mathbf{0}_{3\times1}
        \\[2mm]
        \mathbf{0}_{1\times3}
        &
        \mathbf{0}_{1\times3}
        &
        \widetilde{O}_t\dfrac{d}{\nu}
        &
        \widetilde{O}_t\dfrac{d^2}{\nu}
        &
        \widetilde{O}_t(1-O)
    \end{bmatrix}
    \in\mathbb{R}^{4\times9}.
\end{aligned}
\label{eq:supp_motion_state_jacobian}
\end{equation}
}
Since $\mathbf{c}\in\mathbb{R}^3$ is vector-valued, the second-order
derivatives are evaluated independently for each RGB channel.
Specifically, for $k\in\{r,g,b\}$, applying the second-order chain
rule gives
\begin{equation}
\begin{aligned}
    \frac{\partial^2 c_k}
    {\partial\boldsymbol{\theta}_m^2}
    ={}&
    \mathbf{J}_m^\top
    \frac{\partial^2 c_k}
    {\partial\mathbf{z}_m^2}
    \mathbf{J}_m
    \\
    &+
    \sum_{q\in\{x,y,z\}}
    \frac{\partial c_k}
    {\partial X_{t,q}}
    \frac{\partial^2 X_{t,q}}
    {\partial\boldsymbol{\theta}_m^2}
    +
    \frac{\partial c_k}
    {\partial\widetilde{O}_t}
    \frac{\partial^2\widetilde{O}_t}
    {\partial\boldsymbol{\theta}_m^2}.
\end{aligned}
\label{eq:supp_motion_color_hessian}
\end{equation}
This is the channel-wise form of
Eq.~\eqref{eq:motion_color_hessian}, with
$\mathbf{J}_m=
\partial\mathbf{z}_m/\partial\boldsymbol{\theta}_m$.

For $i,j\in\{1,2,3\}$, the nonzero second-order derivatives of the
time-dependent position are
\begin{equation}
\begin{aligned}
    \frac{\partial^2 X_{t,i}}
    {\partial v_j\partial T}
    &=
    -\kappa\delta_{ij},
    &
    \frac{\partial^2 X_{t,i}}
    {\partial v_j\partial s_t}
    &=
    d\kappa_s\delta_{ij},
    \\
    \frac{\partial^2 X_{t,i}}
    {\partial T\partial s_t}
    &=
    -\kappa_s v_i,
    &
    \frac{\partial^2 X_{t,i}}
    {\partial s_t^2}
    &=
    d\kappa_{ss}v_i.
\end{aligned}
\label{eq:supp_motion_position_second_derivatives}
\end{equation}

The nonzero second-order derivatives of the effective opacity are
\begin{equation}
\begin{aligned}
    \frac{\partial^2\widetilde{O}_t}
    {\partial T^2}
    &=
    \widetilde{O}_t
    \left(
        \frac{d^2}{\nu^2}
        -
        \frac{1}{\nu}
    \right),
    \\
    \frac{\partial^2\widetilde{O}_t}
    {\partial T\partial s_t}
    &=
    \widetilde{O}_t
    \left(
        \frac{d^3}{\nu^2}
        -
        \frac{2d}{\nu}
    \right),
    \\
    \frac{\partial^2\widetilde{O}_t}
    {\partial T\partial o}
    &=
    \widetilde{O}_t(1-O)\frac{d}{\nu},
    \\
    \frac{\partial^2\widetilde{O}_t}
    {\partial s_t^2}
    &=
    \widetilde{O}_t
    \left(
        \frac{d^4}{\nu^2}
        -
        \frac{2d^2}{\nu}
    \right),
    \\
    \frac{\partial^2\widetilde{O}_t}
    {\partial s_t\partial o}
    &=
    \widetilde{O}_t(1-O)\frac{d^2}{\nu},
    \\
    \frac{\partial^2\widetilde{O}_t}
    {\partial o^2}
    &=
    \widetilde{O}_t(1-O)(1-2O).
\end{aligned}
\label{eq:supp_motion_opacity_second_derivatives}
\end{equation}

Here, $\delta_{ij}$ denotes the Kronecker delta. Symmetric
counterparts are implied, and all omitted second-order derivatives
within the motion block are zero.
\subsection{Shape Block Derivatives}
\label{sec:supp_shape_derivatives}

The shape block is defined as
\begin{equation}
    \boldsymbol{\theta}_{s}
    =
    \left[
        \boldsymbol{\ell}^{\top},
        \mathbf{q}^{\top}
    \right]^{\top}
    \in\mathbb{R}^{7},
\end{equation}
where the 3D covariance and its projected image-space covariance are
\begin{equation}
\begin{aligned}
    \mathbf{A}
    &=
    \mathbf{R}
    \operatorname{diag}
    \left(
        e^{2\boldsymbol{\ell}}
    \right)
    \mathbf{R}^{\top},
    \qquad
    \mathbf{R}
    =
    \operatorname{Rot}
    \left(
        \frac{\mathbf{q}}{\|\mathbf{q}\|_{2}}
    \right),
    \\
    \boldsymbol{\Sigma}
    &=
    \mathbf{M}\mathbf{A}\mathbf{M}^{\top},
    \qquad
    \mathbf{M}
    =
    \mathbf{J}_{\pi}\mathbf{R}_{c}.
\end{aligned}
\label{eq:supp_shape_covariance}
\end{equation}
The projection matrix $\mathbf{M}$ is fixed during the shape solve.

The first- and second-order derivatives of the 3D covariance with
respect to the complete shape block are organized as
\begin{equation}
\begin{aligned}
    \frac{\partial\mathbf{A}}
    {\partial\boldsymbol{\theta}_{s}}
    &=
    \left[
        \frac{\partial\mathbf{A}}
        {\partial\boldsymbol{\ell}},
        \;
        \frac{\partial\mathbf{A}}
        {\partial\mathbf{q}}
    \right],
    \\
    \frac{\partial^{2}\mathbf{A}}
    {\partial\boldsymbol{\theta}_{s}^{2}}
    &=
    \begin{bmatrix}
        \dfrac{\partial^{2}\mathbf{A}}
        {\partial\boldsymbol{\ell}^{2}}
        &
        \dfrac{\partial^{2}\mathbf{A}}
        {\partial\boldsymbol{\ell}\partial\mathbf{q}}
        \\[3mm]
        \dfrac{\partial^{2}\mathbf{A}}
        {\partial\mathbf{q}\partial\boldsymbol{\ell}}
        &
        \dfrac{\partial^{2}\mathbf{A}}
        {\partial\mathbf{q}^{2}}
    \end{bmatrix}.
\end{aligned}
\label{eq:supp_shape_3d_covariance_derivatives}
\end{equation}

Since $\boldsymbol{\Sigma}$ is linear in $\mathbf{A}$, its
derivatives are
\begin{equation}
\begin{aligned}
    \frac{\partial\boldsymbol{\Sigma}}
    {\partial\boldsymbol{\theta}_{s}}
    &=
    \mathbf{M}
    \frac{\partial\mathbf{A}}
    {\partial\boldsymbol{\theta}_{s}}
    \mathbf{M}^{\top},
    \\
    \frac{\partial^{2}\boldsymbol{\Sigma}}
    {\partial\boldsymbol{\theta}_{s}^{2}}
    &=
    \mathbf{M}
    \frac{\partial^{2}\mathbf{A}}
    {\partial\boldsymbol{\theta}_{s}^{2}}
    \mathbf{M}^{\top}.
\end{aligned}
\label{eq:supp_shape_projected_derivatives}
\end{equation}

The corresponding first-order color derivative is
\begin{equation}
    \frac{\partial\mathbf{c}}
    {\partial\boldsymbol{\theta}_{s}}
    =
    \frac{\partial\mathbf{c}}{\partial G}
    \left(
        \frac{\partial G}
        {\partial\boldsymbol{\Sigma}}
        :
        \frac{\partial\boldsymbol{\Sigma}}
        {\partial\boldsymbol{\theta}_{s}}
    \right).
\label{eq:supp_shape_first_derivative}
\end{equation}

Under fixed depth ordering and fixed contributions from the other
Gaussians, $\mathbf{c}$ is affine in $G$. For compactness, all
second-order color derivatives are evaluated channel-wise:
\begin{equation}
\begin{aligned}
    \frac{\partial^{2}\mathbf{c}}
    {\partial\boldsymbol{\theta}_{s}^{2}}
    =
    \frac{\partial\mathbf{c}}{\partial G}
    \Bigg[
        &
        \left(
            \frac{\partial\boldsymbol{\Sigma}}
            {\partial\boldsymbol{\theta}_{s}}
        \right)^{\top}
        :
        \frac{\partial^{2}G}
        {\partial\boldsymbol{\Sigma}^{2}}
        :
        \frac{\partial\boldsymbol{\Sigma}}
        {\partial\boldsymbol{\theta}_{s}}
        \\
        &+
        \frac{\partial G}
        {\partial\boldsymbol{\Sigma}}
        :
        \frac{\partial^{2}\boldsymbol{\Sigma}}
        {\partial\boldsymbol{\theta}_{s}^{2}}
    \Bigg].
\end{aligned}
\label{eq:supp_shape_second_derivative}
\end{equation}





\section{Pipeline of our method}
\begin{figure*}[t]
    \centering
    \includegraphics[width=\textwidth]{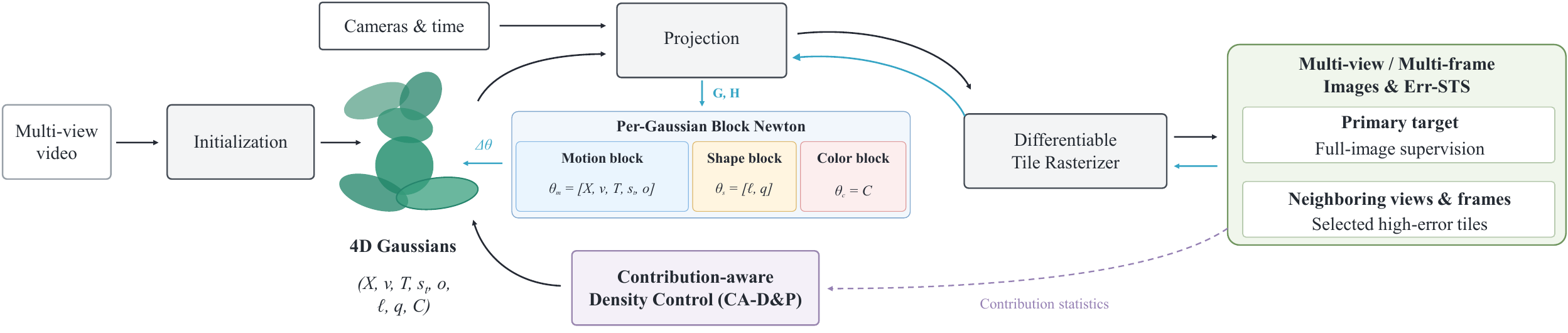}
    \caption{\textbf{Overview of Fast4DGS.}
Block Newton exploits the block-dominant Hessian structure for joint updates within motion, shape, and color blocks, avoiding global solves.
Err-STS complements primary-target full-image supervision with high-error tiles from neighboring views and frames to mitigate overshooting.
CA-D\&P reuses error-weighted contribution statistics for adaptive densification and pruning.}
    \label{fig:framework}
\end{figure*}

As illustrated in Fig.~\ref{fig:framework}, Fast4DGS integrates block Newton optimization, error-guided selected-tile supervision (Err-STS), and contribution-aware densification and pruning (CA-D\&P) into a unified training framework.
We partition each Gaussian's parameters into motion, shape, and color blocks and solve the corresponding local Newton systems.
To provide complementary spatial and temporal constraints efficiently, Err-STS augments primary-target full-image supervision with selected high-error tiles from neighboring views and frames.
The associated error-weighted contribution statistics are further reused by CA-D\&P to refine the Gaussian distribution.

\section{Additional Qualitative Comparisons}
\begin{figure*}
    \centering
    \includegraphics[width=1.0\linewidth]{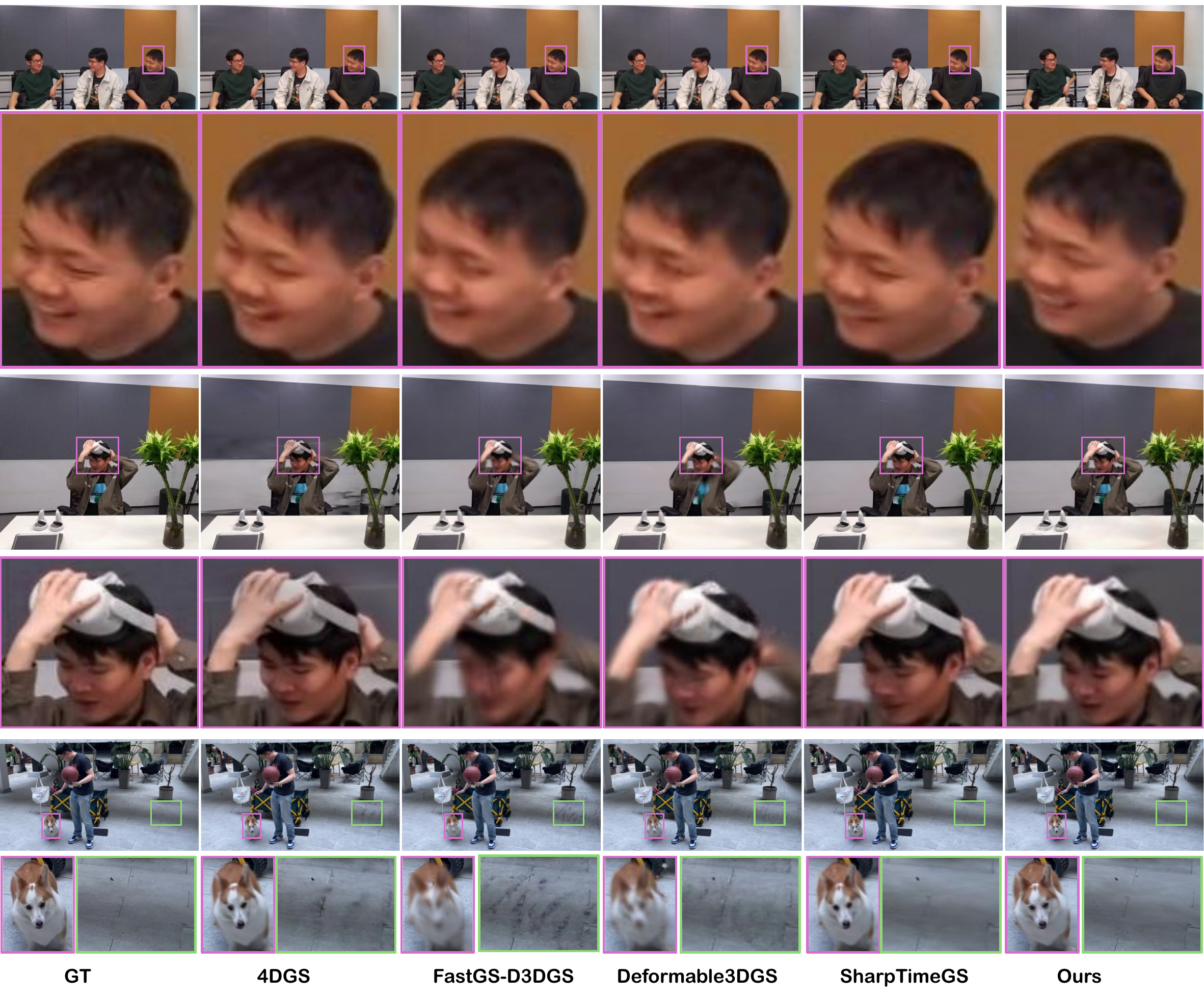}
    \caption{Qualitative comparisons on the SelfCap and Meeting Room datasets.}
    \label{fig:additional_qualitative}
\end{figure*}

We provide additional qualitative comparisons with representative methods in Fig.~\ref{fig:additional_qualitative}. The enlarged regions highlight fine-grained differences in texture details. Compared with existing methods, our approach preserves sharper details and produces fewer rendering artifacts, demonstrating more accurate dynamic reconstruction and better temporal consistency.
\end{document}